\ifdefined\pdfminorversion\pdfminorversion=7\fi
\documentclass[11pt]{article}
\usepackage[final]{acl}

\usepackage{times}
\usepackage{latexsym}
\usepackage[T1]{fontenc}
\usepackage[utf8]{inputenc}
\usepackage{microtype}
\usepackage{inconsolata}
\usepackage{graphicx}

\usepackage{amsmath,amsfonts,bm}

\def\eqref#1{equation~\ref{#1}}

\def\1{\bm{1}}

\def\va{{\bm{a}}}

\def\ve{{\bm{e}}}

\def\vh{{\bm{h}}}

\def\vm{{\bm{m}}}

\def\vq{{\bm{q}}}

\def\vx{{\bm{x}}}

\DeclareMathAlphabet{\mathsfit}{\encodingdefault}{\sfdefault}{m}{sl}
\SetMathAlphabet{\mathsfit}{bold}{\encodingdefault}{\sfdefault}{bx}{n}

\usepackage{amssymb}
\usepackage{booktabs}
\usepackage{multirow}
\graphicspath{{figures/}}

\title{Attention Residuals Work Better\\with Whole Transformer Blocks}
\author{%
  Yucheng Yuan\textsuperscript{1 \textasteriskcentered}\quad
  Yi Du\textsuperscript{1 \textasteriskcentered}\quad
  Shuying Cao\textsuperscript{2 \textasteriskcentered}\quad
  Yuanbo Pang\textsuperscript{3}\\
  \bfseries Haotian Yuan\textsuperscript{4}\quad
  Yuanyuan Tan\textsuperscript{5}\quad
  Peilin Cai\textsuperscript{2}\quad
  Zhihao Dou\textsuperscript{6}\\
  \bfseries Jing Dong\textsuperscript{7}\quad Wang Bill Zhu\textsuperscript{3}\quad
  Jieyu Zhao\textsuperscript{2}\quad
  Yue Zhao\textsuperscript{2}\quad
  Defu Cao\textsuperscript{2}\\[4pt]
  {\normalfont\small\shortstack[c]{%
    \textsuperscript{1}Stanford University\quad
    \textsuperscript{2}University of Southern California\\
    \textsuperscript{3}University of California, Berkeley\quad
    \textsuperscript{4}Independent Researcher\quad
    \textsuperscript{6}Duke University\\
    \textsuperscript{5}Georgia Institute of Technology\quad
    \textsuperscript{7}Columbia University\\[1pt]
    \textsuperscript{\textasteriskcentered}Equal contribution}}%
}
\hypersetup{pdfauthor={Yucheng Yuan, Yi Du, Shuying Cao, Yuanbo Pang, Haotian Yuan, Yuanyuan Tan, Peilin Cai, Zhihao Dou, Jing Dong, Wang Bill Zhu, Jieyu Zhao, Yue Zhao, Defu Cao}}
\hypersetup{pdftitle={Attention Residuals Work Better with Whole Transformer Blocks}}

\begin{document}
\maketitle

\begin{abstract}
Attention Residuals (AttnRes) let each Transformer layer attend over earlier attention and MLP outputs instead of receiving their plain sum.
Full AttnRes gives every output its own weight, while Block AttnRes groups several outputs under one weight to save memory and computation.
The original AttnRes study favors the finer-grained Full variant, which raises the question of whether the efficiency of grouping must come at the expense of model quality.
We find that grouping improves both quality and efficiency when it respects Transformer block boundaries.
On FineWeb-Edu, Block achieves lower validation loss than Full in all 27 paired comparisons across two model sizes, a fourfold range of training budgets, and both dense and mixture-of-experts architectures.
It also reduces GPU time per token by 12--26\% and improves zero-shot accuracy on all four evaluated tasks at 350M parameters.
Crucially, preserving Transformer block boundaries matters more than grouping granularity.
Even when every layer chooses among the same number of groups, pairing the attention and MLP outputs of one block outperforms pairing outputs across neighboring blocks.
Combining two complete blocks retains 98\% of Block's gain over standard residuals, whereas shifting the boundaries by a single sublayer erases almost half of it.
Our results establish residual grouping as a meaningful inductive bias and identify the complete Transformer block as the natural unit for attention over depth.

\end{abstract}

\section{Introduction}
\label{sec:intro}

Each Transformer block makes two updates to a token's representation.
Self-attention gathers information from other positions, and a feed-forward network (MLP) processes the result.
In a standard Transformer, these updates enter a running sum \citep{he2016deep,vaswani2017attention}.
It makes no difference where we put the parentheses.
Over two blocks, we can add each block's updates first or add the attention outputs first and the MLP outputs second.
The next layer receives the same vector.

Attention Residuals (AttnRes) make the parentheses matter.
A layer assigns each group of updates a weight that can vary from token to token.
Suppose the next layer wants to emphasize the second block.
Grouping by block lets it do so with a single weight.
Grouping by type forces it to emphasize both attention outputs together.

\begin{figure*}[t]
  \centering
  \includegraphics[width=\linewidth]{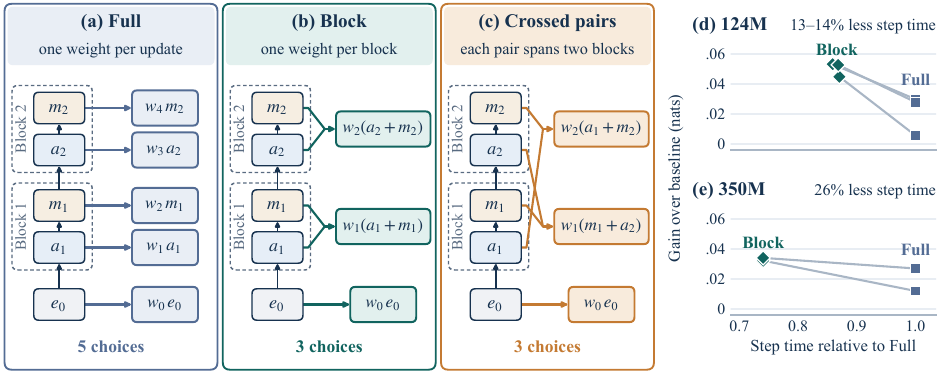}
  \caption{\textbf{What can a layer select with two weights?}
  (a) Full gives each of the four updates its own weight.
  (b) One weight per block lets the layer emphasize both updates from block 2 together.
  (c) Crossing the pairs ties each update to one from the other block.
  (d--e) At both scales, Block has lower loss than Full and faster training steps. Lines connect runs with the same seed.}
  \label{fig:overview}
\end{figure*}

The original AttnRes paper introduced both Full and Block \citep{team2026attention}.
Full gives later layers independent access to every update.
Block sums consecutive updates to save memory and communication.
The authors reported lower loss for Full, yet \citet{su2026low} found a Block configuration that beat Full.
When can giving a layer fewer choices help it learn?

We argue that the answer depends on \emph{which updates share a weight}.
Attention decides how much weight each choice receives.
Grouping decides what a choice contains.
The MLP in a Transformer block can use information that the attention layer has just gathered.
Together, their two outputs give the net change that the block makes to a standard residual stream.
We hypothesize that later layers learn more easily when they can select that change as a unit (Figure~\ref{fig:overview}).

A direct comparison of Block and Full changes both the number of choices and what each choice contains.
We design an experiment that separates the two.
At each depth we hold the number of choices fixed across models.
We change only how the four outputs of two neighboring blocks are paired.
Even swapping the two MLP outputs hurts prediction, though each pair still contains one attention output and one MLP output.
Pairing by type costs nearly the entire gap between Full and Block.
In all 40 comparisons, a grouping that splits a block loses to Block.

This result suggests a way to reduce cost further.
Merging two whole blocks preserves 98\% of the gain over standard residuals.
Pairing each MLP with the attention layer that follows it shifts the boundary by just one sublayer, yet costs nearly half the gain.
With the right groups, seven choices at the final layer beat fourteen.

With one weight per block, training steps are cheaper and the model needs fewer of them.
In 125 training runs on FineWeb-Edu \citep{penedo2024fineweb}, Block beats Full in all 27 paired comparisons across two model sizes, a fourfold range of training budgets, learning-rate sweeps, and mixture-of-experts models.
It reaches Full's final loss with just 62--77\% of Full's GPU time.
At 350M parameters, it also improves zero-shot accuracy on all four tasks with both seeds.
The rule that emerges is simple.
Keep each block intact, then choose how many blocks to combine.

\section{Related Work}
\label{sec:related}

\paragraph{How much should a layer add?}
Highway networks gate the information entering the residual stream \citep{srivastava2015training}.
ReZero learns a scale per branch \citep{bachlechner2021rezero}, LayerScale learns one per channel \citep{touvron2021going}, and DeepNet sets the scale from the network depth \citep{wang2024deepnet}.
Hyper-Connections and mHC maintain several streams and learn how to mix them \citep{zhu2025hyper,xie2025mhc}.
These methods make a choice when writing to the stream.
Once two updates enter a single sum, every later layer sees only their combined effect.

\paragraph{What can a later layer retrieve?}
DLCL and DenseFormer let each layer learn its own mixture of earlier representations \citep{wang2019learning,pagliardini2024denseformer}.
DeepCrossAttention, ANCRe, and AttnRes use attention across depth \citep{heddes2025deepcrossattention,zhang2026ancre,team2026attention}.
The mixture can now vary by token.

Recent work on AttnRes explores low-rank keys \citep{su2026low}, reciprocal attention between streams \citep{yu2026dual}, and an extra sink for attention mass \citep{luo2026attention}.
HAARES gives later layers finer access to the contents of a group \citep{wang2026haares}.
Our question comes one step earlier.
Given a fixed number of choices, how should we form the groups in the first place?

\section{How a Layer Reads Earlier Updates}
\label{sec:background}

\subsection{Attention over Depth}

For one token, let $\ve_0$ be the embedding and let $\va_i$ and $\vm_i$ be the attention and MLP updates from block $i$.
In a pre-norm Transformer \citep{xiong2020layer}, the residual stream after block $i$ is
\begin{equation}
  \vx_i = \ve_0 + \sum_{j=1}^{i} (\va_j + \vm_j).
  \label{eq:standard}
\end{equation}
The next block reads $\vx_i$ after normalization.
The sum gives every update the same coefficient, regardless of which layer reads it.

AttnRes computes a fresh weighted sum before each attention sublayer, before each MLP, and once more before the final output normalization \citep{team2026attention}.
An $L$-block model has $2L+1$ of these sites, and we call each one a \emph{layer}.
At layer $k$, let $c_1,\ldots,c_n$ denote the vectors available for that token.
These are the layer's \emph{choices}.
The layer computes
\begin{align}
  z_j &= \vq_k^\top \mathrm{RMSNorm}_k(c_j), \nonumber\\
  \alpha_j &= \frac{\exp(z_j)}{\sum_{\ell=1}^n \exp(z_\ell)}, \qquad
  \vh_k = \sum_{j=1}^n \alpha_j c_j .
  \label{eq:attnres}
\end{align}
Each layer learns its own query $\vq_k$ and normalization gain \citep{zhang2019root}.
The query is shared across tokens.
The choices vary with the token, so the weights do too.
We normalize the keys and use the original vectors as values.
All queries start at zero, so every choice begins with equal weight.

\subsection{One Weight per Block}
\label{sec:block}

Full offers the embedding and every previous sublayer output as separate choices.
After two blocks its list is
\[
  \ve_0,\quad \va_1,\quad \vm_1,\quad \va_2,\quad \vm_2.
\]
In the rest of the paper, \emph{Block} denotes Block AttnRes with one group per Transformer block.
The same layer now sees
\[
  \ve_0,\quad \va_1+\vm_1,\quad \va_2+\vm_2.
\]
Block forms the sum \emph{before} scoring it.
A layer that assigns weight $\alpha$ to block 1 receives $\alpha(\va_1+\vm_1)$.
It scores the direction of the joint update.
Even if Full learns equal weights for these two outputs, it still computes their scores separately.

There is a natural point in the computation to form this sum.
Self-attention writes $\va_i$ first.
The MLP in the same block can immediately attend to $\va_i$ alongside the earlier blocks.
When the MLP produces $\vm_i$, we add it to $\va_i$ in place.
Every later layer now sees the complete update from block $i$.
Grouping thus preserves the path from attention to its own MLP while coupling the two outputs for all later layers.

\paragraph{How much work does this save?}
With Full, successive layers score $1,2,3,\ldots,2L+1$ choices per token.
With Block the counts are $1,2,2,3,3,\ldots,L+1,L+1$.
Summed over the network, the number of scores is
\begin{align}
  N_{\mathrm{Full}} &= (L+1)(2L+1), \nonumber\\
  N_{\mathrm{Block}} &= (L+1)(L+2)-1 .
  \label{eq:counts}
\end{align}
At 24 blocks this cuts the count from 1{,}225 to 649.
Full and Block learn exactly the same number of query and normalization parameters.

\section{Comparing Groupings}
\label{sec:design}

We vary which updates share a weight in Eq.~(\ref{eq:attnres}) and train each decoder from scratch.
We compare models in pairs, starting from identical backbone weights and feeding them the same tokens in the same order.

\paragraph{Models and data.}
We train on FineWeb-Edu at two scales.
The 124M model has 12 blocks of width 768, and the 350M model has 24 blocks of width 1{,}024.
Each update processes 256 sequences of 2{,}048 tokens.
Our standard runs cover 2.5B tokens at 124M and 7.2B at 350M, about 20 tokens per parameter.
We use three initializations at 124M and two at 350M.
Table~\ref{tab:hyperparams} gives the full configurations.

\paragraph{Training.}
We use AdamW \citep{loshchilov2019decoupled} with weight decay 0.1 and gradient clipping at 1.0.
After warm-up the learning rate follows a cosine schedule down to 10\% of its peak.
We start with peak rates of $6\times10^{-4}$ at 124M and $3\times10^{-4}$ at 350M, then tune them separately for each architecture in Section~\ref{sec:results-recipe}.
All AttnRes models use the same fused Triton kernel \citep{tillet2019triton} and add about 0.03\% to the parameter count of the corresponding baseline.

\paragraph{Loss and training cost.}
We report cross-entropy on held-out text at the end of training.
The gain in nats per token is
\begin{equation}
  \Delta = \mathcal{L}_{\mathrm{baseline}}-\mathcal{L}_{\mathrm{model}}.
  \label{eq:gain}
\end{equation}
The baseline uses standard residuals and matches the learning rate and training budget of each comparison.
Table~\ref{tab:inventory} lists which of the two FineWeb-Edu samples we use for each experiment.

We time training steps after 300 updates and take the median, excluding evaluation and checkpointing.
Full and Block use the same hardware, one H100 at 124M or two B200s at 350M.
Their step times therefore give the same relative savings as GPU time per token.

\section{Which Updates Belong Together?}
\label{sec:results-alignment}

\begin{figure*}[t]
  \centering
  \includegraphics[width=\linewidth]{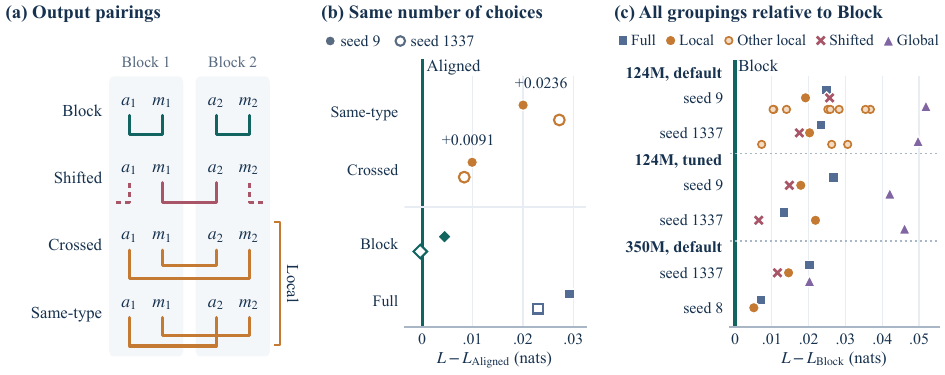}
  \caption{\textbf{Changing partners changes the loss.}
  (a) Block keeps the attention and MLP outputs of each block together. The other pairings split them.
  (b) With the number of choices matched at every layer, crossed pairs cost 0.0091 nats on average and same-type pairs 0.0236. Standard Block and Full appear below the line for comparison.
  (c) Every point lies to the right of the green line and has higher loss than Block.}
  \label{fig:grouping-structure}
\end{figure*}

There are two reasons why Block might learn more easily than Full.
Having fewer choices could simplify the task of assigning weights.
Or a layer might benefit specifically from being able to select the combined update of a Transformer block.
We can distinguish them by swapping partners while holding the number of choices fixed.
If the number alone explains the gain, swapping partners should have little effect.
If the block is the right unit, we should see a loss even when each layer has exactly as many choices as before.

\subsection{Four Updates, Two Weights}
\label{sec:window}

Take two neighboring blocks $i$ and $j=i+1$.
There are exactly three ways to divide their four outputs into two pairs (Figure~\ref{fig:grouping-structure}a).
\[
\begin{array}{lll}
\text{Aligned}   & \va_i+\vm_i & \va_j+\vm_j \\
\text{Crossed}   & \va_i+\vm_j & \va_j+\vm_i \\
\text{Same type} & \va_i+\va_j & \vm_i+\vm_j .
\end{array}
\]
Crossing the pairs is a particularly useful test.
Each sum still contains one attention output and one MLP output.
Only the identity of the MLP changes.

There is a subtlety in running this experiment.
Consider the moment just after block 1 finishes.
With ordinary Block, the next layer already sees $\va_1+\vm_1$.
With crossed pairs, $\va_1$ and $\vm_1$ would still be waiting for their partners.
Simply changing the pairs would give that layer two choices in place of one.

\begin{table*}[t]
\centering
\small
\setlength{\tabcolsep}{10pt}
\begin{tabular}{lrrrrrr}
\toprule
 & \multicolumn{2}{c}{124M, default} & \multicolumn{2}{c}{124M, tuned} & \multicolumn{2}{c}{350M, default} \\
\cmidrule(lr){2-3}\cmidrule(lr){4-5}\cmidrule(lr){6-7}
 & seed 9 & seed 1337 & seed 9 & seed 1337 & seed 1337 & seed 8 \\
\midrule
Block & \textbf{+0.0527} & \textbf{+0.0532} & \textbf{+0.0768} & \textbf{+0.0515} & \textbf{+0.0322} & \textbf{+0.0341} \\
Shifted & +0.0270 & +0.0357 & +0.0620 & +0.0451 & +0.0207 & --- \\
Local & +0.0336 & +0.0329 & +0.0589 & +0.0297 & +0.0177 & +0.0290 \\
Full & +0.0279 & +0.0298 & +0.0501 & +0.0383 & +0.0120 & +0.0270 \\
Global random pairs & +0.0009 & +0.0035 & +0.0348 & +0.0055 & +0.0120 & --- \\
\midrule
Baseline loss & 3.27742 & 3.27251 & 3.13761 & 3.12959 & 2.88258 & 2.87957 \\
\bottomrule
\end{tabular}
\caption{Gains over standard residuals in nats. At 124M we use sample A at the default rate ($6\times10^{-4}$) and B at the tuned rate ($2.4\times10^{-3}$). At 350M we use sample B and the default rate of $3\times10^{-4}$.}
\label{tab:grouping-controls}
\end{table*}

We solve this problem by changing \emph{when} the models form their pairs.
We divide the network into windows of two blocks.
While a window is open, all three models offer a single running sum of the updates so far.
For example, the MLP in block 2 can read $\va_1+\vm_1+\va_2$.
When $\vm_2$ arrives, we replace the running sum with the two pairs and start a fresh window.
All models now offer the same number of choices at every depth and build the running sum in the same way.
Only the pairing of the completed outputs varies.

At 124M, both seeds give the same ordering (Figure~\ref{fig:grouping-structure}b and Table~\ref{tab:window}).
Aligned pairs win, crossed pairs come second, and same-type pairs come last.
Swapping the MLPs raises validation loss by 0.0091 nats on average.
Grouping by type costs 0.0236 nats, almost the entire 0.0241-nat gap between Full and Block on these seeds.
With the number of choices unchanged, changing partners costs as much as going from Block back to Full.

\subsection{Is Adjacency Enough?}
\label{sec:shift}

The attention and MLP in a block are also neighbors in the sequence of updates.
If proximity explains the result, we should be able to shift each pair by one position with little effect.
Pairing $\vm_i$ with $\va_{i+1}$ keeps the two updates adjacent while moving the boundary inside every block.
The first attention output and last MLP output stand alone, giving $L+2$ choices at the final layer including the embedding.

At 124M with seed 9, this shift cuts the gain over standard residuals from 0.0527 to 0.0270 nats, close to Full's 0.0279.
The shift hurts in all five comparisons across learning rates, seeds, and model sizes (Table~\ref{tab:grouping-controls}).
Even among neighbors, the better partner for an MLP is the attention layer that feeds it.

\begin{figure*}[t]
  \centering
  \includegraphics[width=\linewidth]{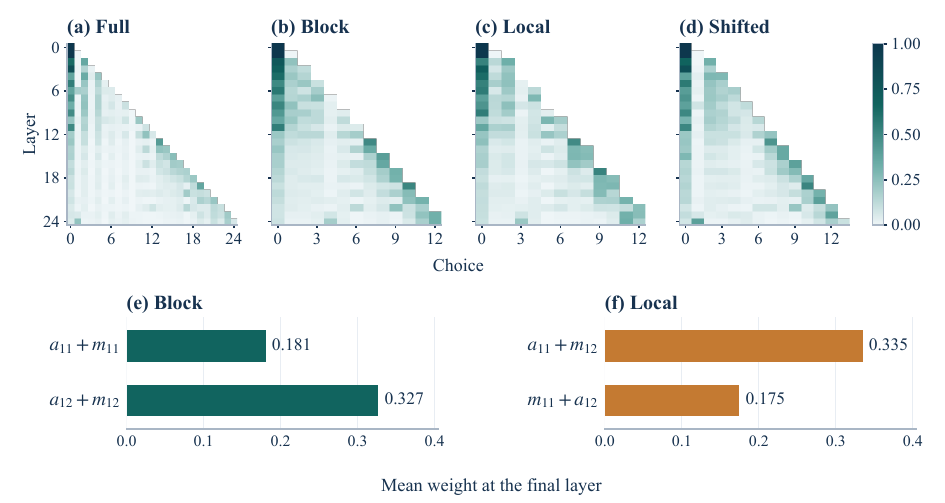}
  \caption{\textbf{Two models put half their weight on the last four updates. Which two get the larger share?}
  (a--d) Each row gives a layer's mean attention weights at 124M, with the embedding first.
  (e--f) Block emphasizes both updates from block 12. The local model emphasizes the MLP from block 12 and the attention output from block 11.}
  \label{fig:routing}
\end{figure*}

\subsection{Pairing Updates as They Arrive}
\label{sec:local}

We now remove the delay.
Each update becomes available as soon as the model computes it and joins its partner when both are ready, as in standard Block.

Our \emph{local} model randomly chooses crossed or same-type pairs in each window.
We fix one pattern per model size across seeds and learning rates.
Block wins all six comparisons, by 0.0198 nats on average at 124M and 0.0098 at 350M (Figure~\ref{fig:grouping-structure}c).

Of the $2^6=64$ possible patterns at 124M, we train nine with one seed and repeat four with another.
All 13 runs finish behind Block (Table~\ref{tab:realizations}).
Pairing outputs at random across the network widens the gap to 0.0202--0.0519 nats.
All 40 models whose groups split a block finish behind Block (Table~\ref{tab:summary}).

\begin{figure*}[t]
  \centering
  \includegraphics[width=\linewidth]{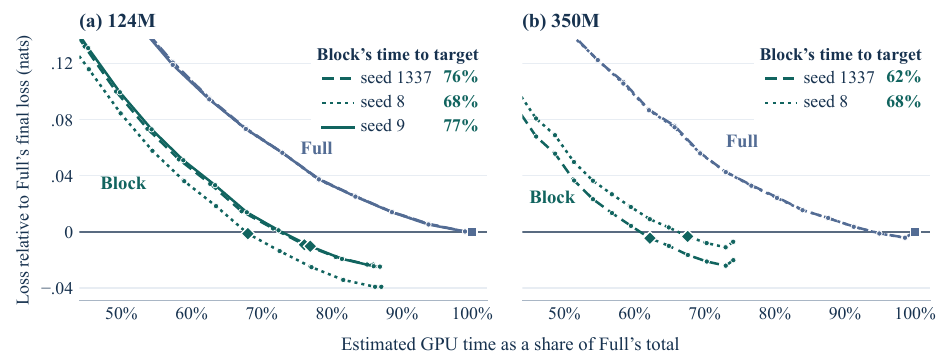}
  \caption{\textbf{Block beats Full's final loss using 62--77\% of Full's GPU budget.}
  Each curve shows validation loss relative to Full's final loss for the same seed.
  Diamonds mark the first evaluation at which Block falls below that target.
  The horizontal axis measures estimated GPU time relative to the entire Full run.}
  \label{fig:time}
\end{figure*}

\subsection{What the Last Layer Selects}
\label{sec:routing}

The trained models illustrate why the parentheses matter.
We average each layer's weights over the same 131{,}072 held-out tokens for the 124M models trained with seed 9 (Figure~\ref{fig:routing}).
At the final layer, Block assigns 50.8\% of its weight to the last four updates and the local model assigns them 51.0\%.

Which updates receive the larger weight?
Block assigns 0.327 to $\va_{12}+\vm_{12}$ and 0.181 to $\va_{11}+\vm_{11}$.
It emphasizes both updates from the last block.
The local model assigns 0.335 to $\va_{11}+\vm_{12}$ and 0.175 to $\vm_{11}+\va_{12}$.
To emphasize the last MLP it must also emphasize the preceding block's attention output.
The attention update from block 12 itself gets the smaller weight.

This is the choice we posed in the introduction.
Both models look back to the same four updates.
Only Block can select the last two together.
Grouping is an inductive bias that settles what a layer can select before any weight is learned.

\section{What Do We Gain over Full?}
\label{sec:results}

\begin{table}[t]
\centering
\small
\setlength{\tabcolsep}{3.3pt}
\begin{tabular}{llrrrr}
\toprule
Scale & Seed & Baseline & $\Delta$ Full & $\Delta$ Block & Full$-$Block \\
\midrule
124M & 1337 & 3.27251 & +0.0298 & \textbf{+0.0532} & +0.0234 \\
 & 8 & 3.27788 & +0.0057 & \textbf{+0.0448} & +0.0392 \\
 & 9 & 3.27742 & +0.0279 & \textbf{+0.0527} & +0.0248 \\
 & mean & & +0.0211 & \textbf{+0.0502} & +0.0291 \\
\midrule
350M & 1337 & 2.88258 & +0.0120 & \textbf{+0.0322} & +0.0202 \\
 & 8 & 2.87957 & +0.0270 & \textbf{+0.0341} & +0.0071 \\
 & mean & & +0.0195 & \textbf{+0.0332} & +0.0136 \\
\bottomrule
\end{tabular}
\caption{Gains over standard residuals at the default rate, using sample A at 124M and B at 350M. The last column gives Block's lead in nats. Table~\ref{tab:main-full} reports the losses.}
\label{tab:main}
\end{table}

No grouping that splits a block keeps up with Block.
But what if we can afford to score every update?
Full could then learn which outputs deserve similar weights and still have the freedom to separate them.

Even with that freedom, Full finishes behind Block in all 27 paired comparisons (Table~\ref{tab:summary}).
Across these pairs, Block lowers validation loss by a median of 0.0270 nats and uses 12--26\% less GPU time per token.
Its lead holds at a fixed token budget, in time to a target loss, on zero-shot tasks, in a mixture of experts, and after tuning and longer training.

\subsection{Lower Loss at the Same Token Budget}
\label{sec:results-main}

At the standard budget, Block more than doubles Full's average gain over the baseline at 124M, from 0.0211 to 0.0502 nats (Table~\ref{tab:main}).
At 350M, the gain rises from 0.0195 to 0.0332.
The lead opens early.
From about 0.8B tokens onward, Block has lower loss than Full at every evaluation in all five runs (Figure~\ref{fig:main-trajectories}).

The deeper model saves the most time.
At 124M, Block cuts step time by 13--14\%.
At 350M, a step takes 3.19 seconds with Block and 4.31 seconds with Full, a reduction of 26\%.
Over 13{,}700 updates, that saves about 4.25 hours on two B200s, or 8.5 GPU-hours per run (Table~\ref{tab:cost-audit}).

\subsection{Reaching Full's Loss Earlier}
\label{sec:time}

A faster step accounts for only part of the speedup.
Block also needs fewer steps to reach the loss that Full achieves at the end of training.
For each seed, we find the first evaluation at which Block beats Full's final loss.
We estimate the GPU time to this point from the number of completed updates and the median time per step.

Figure~\ref{fig:time} shows the two effects together.
At 350M with seed 1337, Full finishes at 2.8706 nats after 7.18B tokens.
Block reaches 2.8660 after 6.03B tokens.
It has processed 84\% as many tokens at 74\% of the cost per token, using just 62\% of Full's total GPU time.
Across the five runs, Block passes the same-seed target with 9--22\% fewer tokens and 23--38\% of Full's GPU budget left.

\begin{table}[t]
\centering
\small
\setlength{\tabcolsep}{3.2pt}
\begin{tabular}{lrrrrrr}
\toprule
 & \multicolumn{3}{c}{Seed 1337} & \multicolumn{3}{c}{Seed 8} \\
\cmidrule(lr){2-4}\cmidrule(lr){5-7}
Task & Base & Full & Block & Base & Full & Block \\
\midrule
HellaSwag & 34.9 & 35.5 & \textbf{35.7} & 35.2 & 35.6 & \textbf{36.3} \\
PIQA & 64.1 & 64.5 & \textbf{65.5} & 64.7 & 64.4 & \textbf{65.2} \\
ARC-Easy & 46.6 & 48.0 & \textbf{48.2} & 48.2 & 46.6 & \textbf{49.2} \\
LAMBADA & 29.3 & 28.9 & \textbf{30.9} & 28.5 & 30.1 & \textbf{31.8} \\
\quad ppl.\ $\downarrow$ & 65.9 & 65.1 & \textbf{53.7} & 70.4 & 59.6 & \textbf{49.5} \\
\bottomrule
\end{tabular}
\caption{Zero-shot accuracy (\%) and LAMBADA perplexity at 350M. HellaSwag and ARC-Easy use scores normalized by length. See Table~\ref{tab:downstream-full} for both scales.}
\label{tab:downstream}
\end{table}

\subsection{Do Better Predictions Transfer?}
\label{sec:transfer}

We test the final checkpoints on HellaSwag \citep{zellers2019hellaswag}, PIQA \citep{bisk2020piqa}, ARC-Easy \citep{clark2018arc}, and LAMBADA \citep{paperno2016lambada} with the LM Evaluation Harness \citep{gao2024harness}.

At 350M, Block leads both Full and standard residuals on all four tasks with both seeds (Table~\ref{tab:downstream}).
The clearest gains come on LAMBADA, which asks for the last word of a passage.
Block raises accuracy over Full by 2.1 and 1.8 percentage points and cuts target-word perplexity from 65.1 to 53.7 and from 59.6 to 49.5.
At 124M, LAMBADA perplexity falls from 260.4 with standard residuals to 222.1 with Full and 206.4 with Block (Table~\ref{tab:downstream-full}).

\begin{table}[t]
\centering
\small
\setlength{\tabcolsep}{3pt}
\begin{tabular}{lrrr}
\toprule
Comparison & Wins & Median & Range \\
\midrule
\multicolumn{4}{l}{\emph{Full minus Block}} \\
Standard recipe & 5/5 & 0.0234 & 0.0071--0.0392 \\
124M sweeps & 16/16 & 0.0277 & 0.0027--0.1238 \\
350M sweep & 4/4 & 0.0346 & 0.0167--0.1188 \\
$\epsilon=0$ and MoE & 2/2 & 0.0244 & 0.0218--0.0270 \\
\textbf{All} & \textbf{27/27} & \textbf{0.0270} & \textbf{0.0027--0.1238} \\
\midrule
\multicolumn{4}{l}{\emph{Groupings that split blocks, relative to Block}} \\
Local, fixed partition & 6/6 & 0.0185 & 0.0051--0.0219 \\
Local, eight more & 11/11 & 0.0259 & 0.0072--0.0368 \\
Shifted & 5/5 & 0.0148 & 0.0064--0.0257 \\
Global random pairs & 5/5 & 0.0461 & 0.0202--0.0519 \\
Other groupings & 13/13 & 0.0258 & 0.0055--0.0504 \\
\textbf{All} & \textbf{40/40} & \textbf{0.0225} & \textbf{0.0051--0.0519} \\
\bottomrule
\end{tabular}
\caption{Block's wins across paired runs. Median and range give the reduction in validation loss relative to each alternative (nats). The 350M sweep adds four rates to the standard runs. Table~\ref{tab:structure-map} describes the other groupings.}
\label{tab:summary}
\end{table}

\subsection{Grouping in a Mixture of Experts}
\label{sec:moe}

The original AttnRes study used mixture-of-experts (MoE) models, in which each token can use a different set of experts within a block \citep{team2026attention}.
Does the block still make a useful unit?
We replace the MLPs in the 124M backbone with eight experts per block and activate two per token.
Block pairs their combined output with the attention update just as it does in a dense block.

With the same peak learning rate of $2.4\times10^{-3}$, Block improves on Full by 0.0267 nats in the dense model and 0.0218 in the MoE model (Table~\ref{tab:factorial}).
On a further 512 held-out sequences, the MoE model with Block gives lower loss on 88\% of sequences.
It also cuts step time by 13\%.
The experts change from token to token, yet their combined update still pairs naturally with the attention output of the same block.

\subsection{Can Full Close the Gap?}
\label{sec:results-recipe}

Given enough training, Full could learn which outputs to weight alike.
We give it up to four times as many tokens and a tuned learning rate, and Block stays ahead in every comparison.
We train the 124M models from scratch on 2.5B, 5.0B, and 10.1B tokens, or $1\times$, $2\times$, and $4\times$ the standard budget.

\begin{figure}[t]
  \centering
  \includegraphics[width=\linewidth]{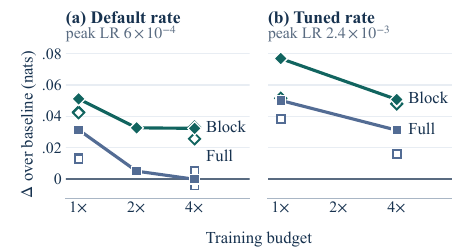}
  \caption{\textbf{Block leads at both learning rates.}
  Each point gives the gain over standard residuals after a complete training run at 124M. Lines connect runs with seed 9. Open markers show the other seeds.}
  \label{fig:budget-recipe}
\end{figure}

\begin{table}[t]
\centering
\small
\setlength{\tabcolsep}{2.2pt}
\begin{tabular}{llrrrr}
\toprule
 & Peak LR & Baseline & $\Delta$ Full & $\Delta$ Block & Full$-$Block \\
\midrule
\multicolumn{6}{l}{\emph{124M, seed 9}} \\
$1\times$ & $6\times10^{-4}$ & 3.2529 & +0.0314 & +0.0511 & +0.0197 \\
 & $1.2\times10^{-3}$ & 3.1680 & +0.0269 & +0.0516 & +0.0247 \\
 & $2.4\times10^{-3}$ & \textbf{3.1376} & +0.0501 & +0.0768 & +0.0267 \\
 & $4.8\times10^{-3}$ & 3.1533 & $-$0.2236 & $-$0.1560 & +0.0676 \\
\addlinespace[2pt]
$2\times$ & $6\times10^{-4}$ & 3.0915 & +0.0050 & +0.0326 & +0.0276 \\
 & $1.2\times10^{-3}$ & 3.0510 & +0.0307 & +0.0464 & +0.0158 \\
\addlinespace[2pt]
$4\times$ & $6\times10^{-4}$ & 2.9898 & $-$0.0002 & +0.0323 & +0.0325 \\
 & $1.2\times10^{-3}$ & 2.9618 & +0.0348 & +0.0376 & +0.0027 \\
 & $2.4\times10^{-3}$ & \textbf{2.9410} & +0.0311 & +0.0507 & +0.0196 \\
 & $4.8\times10^{-3}$ & 2.9599 & $-$0.1444 & $-$0.0206 & +0.1238 \\
\midrule
\multicolumn{6}{l}{\emph{350M, seed 1337}} \\
$1\times$ & $3\times10^{-4}$ & 2.8826 & +0.0120 & +0.0322 & +0.0202 \\
 & $6\times10^{-4}$ & 2.8310 & +0.0083 & +0.0422 & +0.0340 \\
 & $1.2\times10^{-3}$ & 2.8016 & +0.0443 & +0.0610 & +0.0167 \\
 & $2.4\times10^{-3}$ & \textbf{2.7783} & +0.0268 & +0.0621 & +0.0353 \\
 & $4.8\times10^{-3}$ & 7.3978\rlap{$^{\dagger}$} & --- & --- & +0.1188 \\
\bottomrule
\end{tabular}
\caption{Learning-rate sweeps on sample B (nats). Bold marks the best rate for all three models in each full sweep. The dagger marks an unstable baseline. Tables~\ref{tab:budget-grid} and~\ref{tab:lr-ladder} give the full results.}
\label{tab:lr-budget}
\end{table}

\paragraph{Four times as many tokens.}
At the default learning rate, Full's gain over standard residuals shrinks as training gets longer (Figure~\ref{fig:budget-recipe}a).
With seed 9 it falls from 0.0314 nats at $1\times$ to 0.0050 at $2\times$ and essentially zero at $4\times$.
At $4\times$, Full gains 0.0003 nats and Block 0.0303 on average across three seeds.

\paragraph{What tuning changes.}
A single learning rate can obscure how well an architecture learns \citep{melis2018state,bello2021revisiting}.
We double the peak rate at each step of a sweep and select the rate that minimizes final loss for each model (Table~\ref{tab:lr-budget}).
At both $1\times$ and $4\times$, all three models do best at $2.4\times10^{-3}$, four times the default.

Tuning restores Full's advantage over standard residuals (Figure~\ref{fig:budget-recipe}b).
After 10.1B tokens, Full gains 0.0311 nats on seed 9 and 0.0159 on seed 1337.
Block gains 0.0507 and 0.0479 on the same seeds.
It leads Full in all 16 comparisons at 124M (Table~\ref{tab:budget-grid}).
At the tuned rate, Block's mean lead on these seeds grows from 0.0200 nats at 2.5B tokens to 0.0258 at 10.1B.

Block also gains more from tuning.
At $4\times$ with seed 9, doubling the peak rate from $1.2\times10^{-3}$ lowers Full's loss by 0.0171 nats and Block's by 0.0339 (Figure~\ref{fig:lr-response}).
Block's lead grows from 0.0027 to 0.0196 nats.

\paragraph{A larger lead at 350M.}
Block beats Full at all five rates over a sixteenfold range (Table~\ref{tab:lr-ladder}).
All three models again prefer $2.4\times10^{-3}$.
Tuning widens Block's lead from 0.0202 to 0.0353 nats.
At the best rate, Block's gain over standard residuals is 0.0621 nats, 2.3 times Full's gain of 0.0268.

\begin{table}[t]
\centering
\small
\setlength{\tabcolsep}{4pt}
\begin{tabular}{lrrrr}
\toprule
Grouping & Choices & Loss & $\Delta$ & Step \\
\midrule
Full & 25 & 3.24952 & +0.0279 & 1.00 \\
Shifted & 14 & 3.25039 & +0.0270 & 0.83 \\
\midrule
1 block (Block) & 13 & \textbf{3.22470} & \textbf{+0.0527} & 0.87 \\
2 blocks & 7 & 3.22595 & +0.0515 & 0.80 \\
3 blocks & 5 & 3.23501 & +0.0424 & 0.78 \\
4 blocks & 4 & 3.24400 & +0.0334 & 0.77 \\
\bottomrule
\end{tabular}
\caption{Merging whole blocks versus shifting the boundary at 124M (seed 9). Choices are counted at the final layer and include the embedding. We report loss, gain over standard residuals (3.27742), and step time relative to Full.}
\label{tab:granularity}
\end{table}

\section{How Many Blocks per Group?}
\label{sec:granularity}

If keeping blocks intact matters more than the number of choices, we should be able to combine complete blocks at little cost to prediction quality.
We test this prediction at 124M by merging consecutive blocks (Table~\ref{tab:granularity}).
Every later layer then spends just one weight on both blocks.

\paragraph{Seven choices beat fourteen.}
Merging adjacent blocks in pairs leaves six groups and the embedding at the final layer.
Shifting the boundary by one sublayer leaves fourteen choices.
The model with seven choices trains faster and achieves almost twice the gain over standard residuals, 0.0515 versus 0.0270 nats.

Measured from the same starting point, merging two blocks raises loss by just 0.00125 nats.
Shifting the boundary raises it by 0.02569, over twenty times as much.
The first change removes the ability to weight neighboring blocks separately.
The second removes the ability to select any block intact.

We can also compare groupings with exactly seven choices.
Random groups of four updates yield a gain of 0.0024 nats.
Grouping four neighboring attention outputs together and four neighboring MLP outputs together raises it to 0.0139.
Pairing complete blocks gives 0.0515 at the same count (Table~\ref{tab:structure-map}).
The spread among these three groupings, 0.0491 nats, is twice the gap between Block and Full.
Of all the groupings in Table~\ref{tab:structure-map}, the three best keep whole blocks together.

\paragraph{How far to merge.}
Two blocks per group retain 98\% of the gain from one block per group and cut step time to 80\% of Full's.
Even four blocks per group still beat Full.
Four choices at the final layer gain 0.0334 nats at 77\% of the step time, while Full's twenty-five gain 0.0279.

\paragraph{Could a trained model choose better groups?}
A trained Full model suggests another way to form seven groups.
We repeatedly merge the two groups that later layers weight most alike until six groups and the embedding remain.
A fresh model trained with these groups gains 0.0207 nats (Table~\ref{tab:structure-map}).
Grouping consecutive blocks more than doubles that gain and needs no preliminary training run.

\section{Conclusion}
\label{sec:conclusion}

The parentheses in a residual sum become an architectural choice as soon as a model can weight the terms.
Putting them around each Transformer block lets the MLP use the attention output immediately and lets later layers select both updates together.
Splitting a block does worse, and so does giving each update its own weight.
Every method that lets a layer choose among earlier outputs faces the same decision, and our results make the Transformer block the natural unit.

We recommend starting with one weight per Transformer block.
This choice beats Full in all 27 paired comparisons and reaches Full's final loss with 23--38\% of the GPU budget to spare.
When a model can afford fewer choices, merge neighboring blocks and keep each block intact.\label{sec:end-of-content}

\section*{Limitations}

We compare group sizes from one to four blocks at 124M parameters.
At 350M, we use one block per group, so the best group size at that depth remains open.
All models train on English web text with a context length of 2{,}048 tokens.
Our timing results cover training on H100 and B200 GPUs.
Inference latency also depends on how the serving system caches earlier outputs.

\bibliography{references}

\appendix
\setcounter{table}{0}
\renewcommand{\thetable}{S\arabic{table}}
\renewcommand{\theHtable}{supp.\arabic{table}}
\setcounter{figure}{0}
\renewcommand{\thefigure}{S\arabic{figure}}
\renewcommand{\theHfigure}{supp.\arabic{figure}}
\section{Implementation and Evaluation}
\label{app:repro}

\paragraph{Code availability.}
Upon acceptance, we will release our training code under an open-source license, including the fused Triton kernel, the exact groupings, and the configurations for all 125 runs.

\paragraph{Training.}
Full and Block use the same implementation of attention over depth.
The kernel takes either individual updates or sums of updates as input.
Tables~\ref{tab:hyperparams} and~\ref{tab:inventory} give the model settings and training runs.
The 27 Full--Block comparisons include the five standard pairs, 16 budget and learning-rate settings at 124M, four additional rates at 350M, the MoE pair, and a pair with RMSNorm $\epsilon=0$.
In the last pair, Full and Block reach losses of 3.24861 and 3.22163.

\paragraph{Zero-shot evaluation.}
We use the default prompts in the LM Evaluation Harness (version 0.4.8) on HellaSwag validation (10{,}042 items), PIQA validation (1{,}838), ARC-Easy test (2{,}376), and OpenAI LAMBADA (5{,}153).
Each sequence starts with the end-of-text token.

\paragraph{Mixtures of experts.}
Each MoE layer routes a token to two of eight SwiGLU experts and combines their outputs with a softmax over the selected pair \citep{jiang2024mixtral}.
Each expert has width 1{,}024, so the active pair matches the dense MLP's width of 2{,}048.
Total parameters increase from 123.6M to 293.6M.
We train with a load-balancing loss weighted by 0.01 \citep{fedus2022switch} and report language modeling loss.
On 512 additional held-out sequences, Block reduces mean loss by 0.0204 nats.

\clearpage
\begin{table*}[tp]
\centering
\small
\setlength{\tabcolsep}{8pt}
\begin{tabular*}{\linewidth}{@{\extracolsep{\fill}}llrrrrrr@{}}
\toprule
Scale & Seed & Baseline & Full & $\Delta$ & Block & $\Delta$ & Full$-$Block \\
\midrule
124M & 1337 & 3.27251 & 3.24267 & +0.0298 & 3.21932 & +0.0532 & +0.0234 \\
124M & 8 & 3.27788 & 3.27222 & +0.0057 & 3.23305 & +0.0448 & +0.0392 \\
124M & 9 & 3.27742 & 3.24952 & +0.0279 & 3.22470 & +0.0527 & +0.0248 \\
124M & mean & & & +0.0211 & & +0.0502 & +0.0291 \\
\midrule
350M & 1337 & 2.88258 & 2.87055 & +0.0120 & 2.85036 & +0.0322 & +0.0202 \\
350M & 8 & 2.87957 & 2.85256 & +0.0270 & 2.84549 & +0.0341 & +0.0071 \\
350M & mean & & & +0.0195 & & +0.0332 & +0.0136 \\
\bottomrule
\end{tabular*}
\caption{Final validation loss for each training run in Table~\ref{tab:main}. Gains ($\Delta$) and differences are in nats per token. The last column measures Block's lead over Full.}
\label{tab:main-full}
\end{table*}

\begin{figure*}[tp]
  \centering
  \includegraphics[width=\linewidth]{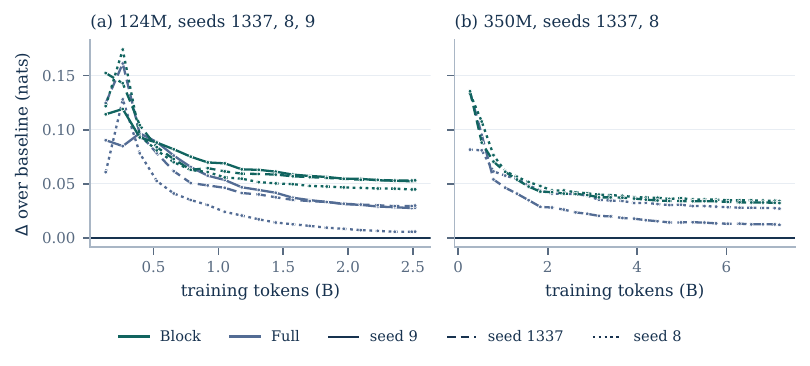}
  \caption{Validation loss reduction relative to standard residuals at the same step. At both scales, Block stays ahead of Full from about 0.8B tokens onward.}
\label{fig:main-trajectories}
\end{figure*}

\begin{table*}[tp]
\centering
\small
\setlength{\tabcolsep}{4pt}
\begin{tabular*}{\linewidth}{@{\extracolsep{\fill}}llrrrrrrr@{}}
\toprule
Scale & Model & Seed & GPUs & Step (s) & Q1--Q3 (s) & GPU time vs.\ baseline & Step vs.\ Full & Train h \\
\midrule
124M & Baseline & 1337 & 1 & 3.62 & 3.61--3.62 & 1.00 & --- & 4.8 \\
124M & Full & 1337 & 1 & 5.34 & 5.33--5.36 & 1.47 & 1.000 & 7.1 \\
124M & Block & 1337 & 1 & 4.58 & 4.58--4.60 & 1.27 & 0.859 & 6.1 \\
124M & Baseline & 8 & 1 & 3.61 & 3.61--3.61 & 1.00 & --- & 4.8 \\
124M & Full & 8 & 1 & 5.32 & 5.30--5.35 & 1.47 & 1.000 & 7.1 \\
124M & Block & 8 & 1 & 4.63 & 4.62--4.65 & 1.28 & 0.870 & 6.2 \\
124M & Baseline & 9 & 1 & 3.62 & 3.61--3.62 & 1.00 & --- & 4.8 \\
124M & Full & 9 & 1 & 5.34 & 5.34--5.34 & 1.48 & 1.000 & 7.1 \\
124M & Block & 9 & 1 & 4.64 & 4.64--4.64 & 1.28 & 0.868 & 6.2 \\
350M & Baseline & 1337 & 1 & 4.04 & 4.04--4.04 & 1.00 & --- & 15.4 \\
350M & Full & 1337 & 2 & 4.31 & 4.31--4.31 & 2.14 & 1.000 & 16.4 \\
350M & Block & 1337 & 2 & 3.19 & 3.19--3.19 & 1.58 & 0.741 & 12.2 \\
350M & Baseline & 8 & 1 & 4.05 & 4.05--4.05 & 1.00 & --- & 15.4 \\
350M & Full & 8 & 2 & 4.31 & 4.31--4.31 & 2.13 & 1.000 & 16.4 \\
350M & Block & 8 & 2 & 3.19 & 3.19--3.19 & 1.58 & 0.741 & 12.1 \\
\bottomrule
\end{tabular*}
\caption{Training time at the standard budget. Step times are medians and quartiles after step 300. GPU time accounts for device count and uses the same-seed baseline as the reference. Hours are estimates from median step times, excluding evaluation and checkpointing. Block saves 13--26\% of Full's GPU time per token in these five pairs. The 12\% lower bound across all 27 pairs comes from the 124M RMSNorm $\epsilon=0$ control (seed 9), where median step time falls from 5.2886 to 4.6470 seconds.}
\label{tab:cost-audit}
\end{table*}

\clearpage
\begin{table*}[tp]
\centering
\normalsize
\renewcommand{\arraystretch}{1.2}
\setlength{\tabcolsep}{4pt}
\begin{tabular*}{\linewidth}{@{\extracolsep{\fill}}llrrrrrrrr@{}}
\toprule
 & & \multicolumn{2}{c}{HellaSwag} & \multicolumn{2}{c}{PIQA} & \multicolumn{2}{c}{ARC-Easy} & \multicolumn{2}{c}{LAMBADA} \\
\cmidrule(lr){3-4}\cmidrule(lr){5-6}\cmidrule(lr){7-8}\cmidrule(lr){9-10}
Checkpoint & Model & acc. & norm. & acc. & norm. & acc. & norm. & acc. & ppl.\ $\downarrow$ \\
\midrule
124M, seed 9 & Baseline & 28.03 & 29.11 & \textbf{62.13} & \textbf{60.77} & 48.36 & 42.80 & 20.73 & 260.36 \\
 & Full & 28.06 & 29.52 & 61.92 & 60.07 & 47.94 & \textbf{44.02} & 20.26 & 222.08 \\
 & Block & \textbf{28.13} & \textbf{30.23} & 61.37 & 59.96 & \textbf{48.57} & \textbf{44.02} & \textbf{21.73} & \textbf{206.44} \\
\midrule
350M, seed 1337 & Baseline & 30.95 & 34.88 & 64.09 & 63.82 & 52.40 & 46.63 & 29.32 & 65.95 \\
 & Full & 30.82 & 35.51 & 64.47 & 64.42 & 55.09 & 48.02 & 28.86 & 65.06 \\
 & Block & \textbf{31.55} & \textbf{35.74} & \textbf{65.51} & \textbf{64.91} & \textbf{55.72} & \textbf{48.19} & \textbf{30.93} & \textbf{53.66} \\
\midrule
350M, seed 8 & Baseline & 30.84 & 35.24 & 64.74 & 64.36 & 55.98 & 48.23 & 28.49 & 70.38 \\
 & Full & 31.14 & 35.64 & 64.36 & 63.87 & 55.60 & 46.63 & 30.06 & 59.63 \\
 & Block & \textbf{31.45} & \textbf{36.34} & \textbf{65.18} & \textbf{65.23} & \textbf{56.78} & \textbf{49.16} & \textbf{31.85} & \textbf{49.46} \\
\midrule
\multicolumn{2}{l}{Largest standard error} & 0.46 & 0.48 & 1.14 & 1.14 & 1.03 & 1.03 & 0.65 & --- \\
\bottomrule
\end{tabular*}
\caption{Zero-shot accuracy (\%) with raw and length-normalized log-likelihoods and target-word perplexity on LAMBADA. Bold marks the best score within each group. The last row gives the largest standard error in each column.}
\label{tab:downstream-full}
\end{table*}

\begin{table*}[tp]
\centering
\normalsize
\renewcommand{\arraystretch}{1.2}
\setlength{\tabcolsep}{3.3pt}
\begin{tabular*}{\linewidth}{@{\extracolsep{\fill}}lrrrr@{}}
\toprule
FFN & Full & Block & Full$-$Block & Relative step time \\
\midrule
Dense & 3.08754 & 3.06081 & +0.0267 & 0.86 \\
MoE & 3.00082 & 2.97903 & +0.0218 & 0.87 \\
\bottomrule
\end{tabular*}
\caption{Validation loss in nats and Block's median step time relative to Full. All models use the 12-block backbone, seed 9, 2.5B tokens, and a peak learning rate of $2.4\times10^{-3}$.}
\label{tab:factorial}
\end{table*}

\clearpage
\begin{table*}[tp]
\centering
\small
\begin{tabular*}{\linewidth}{@{\extracolsep{\fill}}lrrl@{}}
\toprule
Grouping & Choices & Gain & Construction \\
\midrule
Aligned pairs in windows & 13 & \textbf{+0.0572} & Pair after two blocks finish \\
Block & 13 & +0.0527 & One complete block \\
Two blocks & 7 & +0.0515 & Two complete blocks \\
Crossed pairs in windows & 13 & +0.0472 & Pair after two blocks finish \\
Three blocks & 5 & +0.0424 & Three complete blocks \\
Same-type pairs in windows & 13 & +0.0371 & Pair after two blocks finish \\
Local & 13 & +0.0336 & Fixed pattern from Table~\ref{tab:realizations}\\
Four blocks & 4 & +0.0334 & Four complete blocks \\
Finer groups near the top & 7 & +0.0308 & Double group size going backward \\
Local, eight more patterns & 13 & +0.0294 & Mean over the eight patterns \\
Full & 25 & +0.0279 & Individual sublayers \\
Shifted & 14 & +0.0270 & Pair each MLP with the next attention \\
Shifted, embedding paired & 13 & +0.0270 & Also add $\ve_0$ to $\va_1$ \\
Finer groups near the input & 7 & +0.0233 & Double group size going forward \\
Similar attention weights & 7 & +0.0207 & Merge by weights learned in Full \\
Four outputs of one type & 7 & +0.0139 & Group within four consecutive blocks \\
Random groups of four & 7 & +0.0024 & Shuffle all sublayer outputs \\
Random pairs & 13 & +0.0009 & Shuffle all sublayer outputs \\
\bottomrule
\end{tabular*}\par\smallskip
\begin{tabular*}{\linewidth}{@{\extracolsep{\fill}}lcrrrrr@{}}
\toprule
Grouping & Sample & Seed & Peak LR & Loss & Block loss & $L-L_{\mathrm{Block}}$ \\
\midrule
Finer groups near the top & A & 1337 & $6\times10^{-4}$ & 3.23781 & 3.21932 & +0.01849 \\
Shifted, embedding paired & A & 1337 & $6\times10^{-4}$ & 3.24249 & 3.21932 & +0.02317 \\
Shifted, embedding paired & B & 9 & $2.4\times10^{-3}$ & 3.10694 & 3.06081 & +0.04613 \\
\bottomrule
\end{tabular*}
\caption{The upper panel ranks gains over the baseline loss of 3.27742 at 124M (seed 9, default rate). Choices are counted at the final layer and include the embedding. The two variable-size schemes leave two outputs separate at one end of the sequence, then group the remaining outputs in sets of $2,4,8,\ldots$ from that end. The lower panel reports three additional 124M runs and their matched Block losses for ``Other groupings'' in Table~\ref{tab:summary}.}
\label{tab:structure-map}
\end{table*}

\begin{table*}[tp]
\centering
\small
\setlength{\tabcolsep}{5pt}
\begin{tabular*}{\linewidth}{@{\extracolsep{\fill}}llrrrrrr@{}}
\toprule
 & & \multicolumn{3}{c}{Seed 9} & \multicolumn{3}{c}{Seed 1337} \\
\cmidrule(lr){3-5}\cmidrule(lr){6-8}
Pairing & Windows 1--6 & Loss & $-$Block & $-$Full & Loss & $-$Block & $-$Full \\
\midrule
Fixed & \texttt{XXTXTX} & 3.24384 & +0.0191 & $-$0.0057 & 3.23957 & +0.0203 & $-$0.0031 \\
Pattern 1 & \texttt{TXXTTT} & 3.25297 & +0.0283 & +0.0035 & 3.24558 & +0.0263 & +0.0029 \\
Pattern 2 & \texttt{XXTTXX} & 3.23522 & +0.0105 & $-$0.0143 & 3.22655 & +0.0072 & $-$0.0161 \\
Pattern 3 & \texttt{TXTXXT} & 3.24991 & +0.0252 & +0.0004 & 3.24992 & +0.0306 & +0.0073 \\
Pattern 4 & \texttt{XXTTTX} & 3.23868 & +0.0140 & $-$0.0108 & --- & --- & --- \\
Pattern 5 & \texttt{TTXTXT} & 3.25057 & +0.0259 & +0.0011 & --- & --- & --- \\
Pattern 6 & \texttt{TXTXTT} & 3.26147 & +0.0368 & +0.0120 & --- & --- & --- \\
Pattern 7 & \texttt{TTTXTX} & 3.26014 & +0.0354 & +0.0106 & --- & --- & --- \\
Pattern 8 & \texttt{XTXTXX} & 3.23502 & +0.0103 & $-$0.0145 & --- & --- & --- \\
\midrule
Mean &  &  & +0.0228 & $-$0.0020 &  & +0.0211 & $-$0.0023 \\
Std. dev. &  &  & 0.0100 & 0.0100 &  & 0.0102 & 0.0102 \\
\bottomrule
\end{tabular*}
\caption{Local pairings at 124M. Each letter describes one two-block window, with \texttt{X} for crossed and \texttt{T} for same-type pairs. Differences are relative to Block and Full at the same seed.}
\label{tab:realizations}
\end{table*}

\begin{table*}[tp]
\centering
\small
\setlength{\tabcolsep}{4pt}
\begin{tabular*}{\linewidth}{@{\extracolsep{\fill}}lrrrr@{}}
\toprule
 & \multicolumn{2}{c}{Seed 9} & \multicolumn{2}{c}{Seed 1337} \\
\cmidrule(lr){2-3}\cmidrule(lr){4-5}
Pairing & Loss & $-$Aligned & Loss & $-$Aligned \\
\midrule
Aligned & 3.22025 & --- & 3.21968 & --- \\
Crossed & 3.23018 & +0.0099 & 3.22804 & +0.0084 \\
Same-type & 3.24029 & +0.0200 & 3.24691 & +0.0272 \\
\midrule
Block & 3.22470 & +0.0045 & 3.21932 & $-$0.0004 \\
Full & 3.24952 & +0.0293 & 3.24267 & +0.0230 \\
\bottomrule
\end{tabular*}
\caption{Loss at 124M when each two-block window supplies one running sum until both blocks finish. The difference columns compare each model with aligned pairs. We include standard Block and Full for reference.}
\label{tab:window}
\end{table*}

\clearpage
\begin{figure*}[tp]
  \centering
  \includegraphics[width=\linewidth]{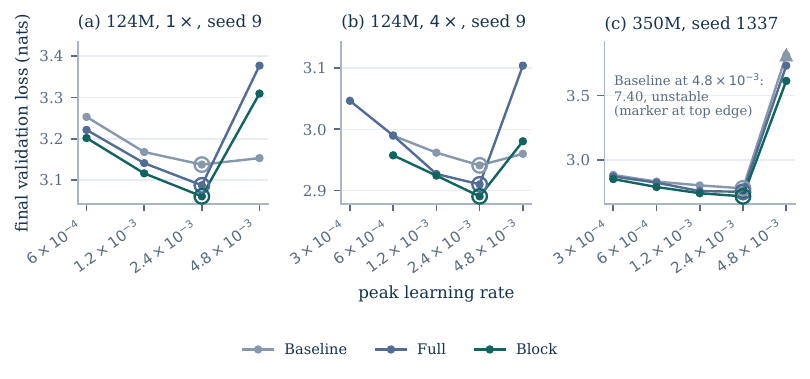}
  \caption{Validation loss across peak learning rates for the 124M model at two budgets (seed 9) and the 350M model (seed 1337). Rings mark each model's lowest loss.}
\label{fig:lr-response}
\end{figure*}

\begin{table*}[tp]
\centering
\small
\setlength{\tabcolsep}{6pt}
\begin{tabular*}{\linewidth}{@{\extracolsep{\fill}}llrrrrr@{}}
\toprule
Budget & Peak LR & Seed & Baseline & $\Delta$ Full & $\Delta$ Block & Full$-$Block \\
\midrule
$1\times$ & $6\times10^{-4}$ (default) & 9 & 3.25292 & +0.0314 & +0.0511 & +0.0197 \\
$1\times$ & $6\times10^{-4}$ (default) & 1337 & 3.24124 & +0.0136 & +0.0427 & +0.0291 \\
$1\times$ & $6\times10^{-4}$ (default) & 8 & 3.24975 & +0.0125 & +0.0423 & +0.0297 \\
$1\times$ & $1.2\times10^{-3}$ & 9 & 3.16798 & +0.0269 & +0.0516 & +0.0247 \\
$1\times$ & $2.4\times10^{-3}$ (best tested) & 9 & 3.13761 & +0.0501 & +0.0768 & +0.0267 \\
$1\times$ & $2.4\times10^{-3}$ (best tested) & 1337 & 3.12959 & +0.0383 & +0.0515 & +0.0132 \\
$1\times$ & $4.8\times10^{-3}$ & 9 & 3.15325 & $-$0.2236 & $-$0.1560 & +0.0676 \\
\midrule
$2\times$ & $6\times10^{-4}$ (default) & 9 & 3.09146 & +0.0050 & +0.0326 & +0.0276 \\
$2\times$ & $1.2\times10^{-3}$ & 9 & 3.05098 & +0.0307 & +0.0464 & +0.0158 \\
\midrule
$4\times$ & $6\times10^{-4}$ (default) & 9 & 2.98975 & $-$0.0002 & +0.0323 & +0.0325 \\
$4\times$ & $6\times10^{-4}$ (default) & 1337 & 2.98907 & +0.0053 & +0.0331 & +0.0278 \\
$4\times$ & $6\times10^{-4}$ (default) & 8 & 2.99312 & $-$0.0042 & +0.0256 & +0.0298 \\
$4\times$ & $1.2\times10^{-3}$ & 9 & 2.96181 & +0.0348 & +0.0376 & +0.0027 \\
$4\times$ & $2.4\times10^{-3}$ (best tested) & 9 & 2.94102 & +0.0311 & +0.0507 & +0.0196 \\
$4\times$ & $2.4\times10^{-3}$ (best tested) & 1337 & 2.94151 & +0.0159 & +0.0479 & +0.0320 \\
$4\times$ & $4.8\times10^{-3}$ & 9 & 2.95988 & $-$0.1444 & $-$0.0206 & +0.1238 \\
\bottomrule
\end{tabular*}
\caption{The 16 paired training conditions at 124M. Each gain is measured against the baseline at the same learning rate, training budget, and seed. The $4\times$ budget is 19{,}200 updates.}
\label{tab:budget-grid}
\end{table*}

\begin{table*}[tp]
\centering
\small
\setlength{\tabcolsep}{6pt}
\begin{tabular*}{\linewidth}{@{\extracolsep{\fill}}lrrrrrr@{}}
\toprule
Peak LR & Baseline & Full & $\Delta$ Full & Block & $\Delta$ Block & Full$-$Block \\
\midrule
$3\times10^{-4}$ (default) & 2.88258 & 2.87055 & +0.0120 & 2.85036 & +0.0322 & +0.0202 \\
$6\times10^{-4}$ & 2.83101 & 2.82275 & +0.0083 & 2.78878 & +0.0422 & +0.0340 \\
$1.2\times10^{-3}$ & 2.80159 & 2.75726 & +0.0443 & 2.74059 & +0.0610 & +0.0167 \\
$2.4\times10^{-3}$ (best) & \textbf{2.77833} & \textbf{2.75153} & \textbf{+0.0268} & \textbf{2.71624} & \textbf{+0.0621} & \textbf{+0.0353} \\
$4.8\times10^{-3}$ & 7.39775$^{\dagger}$ & 3.73216 & (+3.666) & 3.61339 & (+3.784) & +0.1188 \\
\bottomrule
\end{tabular*}
\caption{The 350M learning-rate sweep (seed 1337). Bold marks the lowest loss of each model. Parentheses mark gains relative to the unstable baseline ($^\dagger$).}
\label{tab:lr-ladder}
\end{table*}

\clearpage
\begin{table*}[tp]
\centering
\small
\setlength{\tabcolsep}{8pt}
\begin{tabular*}{\linewidth}{@{\extracolsep{\fill}}lll@{}}
\toprule
 & 124M & 350M \\
\midrule
Blocks / width / heads & 12 / 768 / 12 & 24 / 1024 / 16 \\
FFN width / activation & 2048 / SwiGLU & 2816 / SwiGLU \\
Attention & 12 heads, causal, no KV sharing & 16 heads, same \\
Tokenizer & GPT-2 BPE, 50{,}257 padded to 50{,}304 & same \\
Vocabulary / tied embeddings & 50304 / yes & 50304 / yes \\
Sequence length / RoPE $\theta$ & 2048 / 10000 & 2048 / 10000 \\
Base init std & 0.02 & 0.02 \\
Global batch (sequences / tokens) & 256 / 524{,}288 & 256 / 524{,}288 \\
Standard budget (steps / tokens) & 4,800 / 2.5B & 13,700 / 7.2B \\
Optimizer & AdamW ($\beta_1=0.9$, $\beta_2=0.95$, $\epsilon=10^{-8}$) & same \\
Default peak LR / min ratio & $6\times10^{-4}$ / 0.1 & $3\times10^{-4}$ / 0.1 \\
Warm-up steps & 200 & 300 \\
Weight decay / grad clip ($\ell_2$ norm) & 0.1 / 1.0 & 0.1 / 1.0 \\
RMSNorm $\epsilon$ (all norms) & $10^{-6}$ & $10^{-6}$ \\
Precision & bf16 autocast, fp32 master weights & same \\
Parameters (baseline / AttnRes) & 123,587,328 / 123,625,728 & 359,842,816 / 359,943,168 \\
Eval interval / eval tokens & 250 / 10,485,760 & 500 / 10,485,760 \\
Checkpoint interval & 1200 & 2000 \\
Depth-attention kernel / key norm & softmax / RMSNorm & same \\
Depth-attention implementation & fused Triton kernel & fused Triton kernel \\
Hardware (baseline / AttnRes) & 1$\times$H100 / 1$\times$H100 & 1$\times$B200 / 2$\times$B200 \\
\bottomrule
\end{tabular*}
\caption{Default model and training settings. The standard deviation for attention and MLP output projections is $0.02/\sqrt{2L}$. Depth queries start at zero and normalization gains at one. We apply weight decay to matrices.}
\label{tab:hyperparams}
\end{table*}

\begin{table*}[tp]
\centering
\small
\setlength{\tabcolsep}{7pt}
\begin{tabular*}{\linewidth}{@{\extracolsep{\fill}}llrll@{}}
\toprule
Scale & Experiment & Runs & Sample & Seeds \\
\midrule
124M & Standard comparison & 9 & A & 1337, 8, 9 \\
 & Two to four blocks per group & 3 & A & 9 \\
 & RMSNorm with $\epsilon=0$ & 2 & A & 9 \\
 & Other groupings, default rate & 14 & A & 9, 1337 \\
 & Eight more local pairings & 11 & A & 9, 1337 \\
 & Three pairings per window & 6 & A & 9, 1337 \\
 & Other groupings, tuned rate & 7 & B & 9, 1337 \\
 & Budgets and learning rates & 49 & B & 9, 1337, 8 \\
 & MoE & 2 & B & 9 \\
\midrule
350M & Standard comparison & 6 & B & 1337, 8 \\
 & Four additional learning rates & 12 & B & 1337 \\
 & Other groupings & 4 & B & 1337, 8 \\
\midrule
 & Total & 125 & & \\
\bottomrule
\end{tabular*}
\caption{Training runs by FineWeb-Edu sample. A and B correspond to \texttt{fineweb\_edu} and \texttt{fineweb\_edu\_100bt}. Each row lists the seeds used across its runs. The dense comparison in Table~\ref{tab:factorial} also appears in the 124M sweep and counts once.}
\label{tab:inventory}
\end{table*}

\end{document}